\pdfoutput=1
\documentclass[10pt,twocolumn,letterpaper]{article}
\usepackage[pagenumbers]{iccv}
\usepackage{microtype}
\usepackage{colortbl}
\usepackage{multirow}
\usepackage{makecell}
\definecolor{rowhl}{HTML}{EFF6FF}

\definecolor{cvprblue}{rgb}{0.21,0.49,0.74}
\usepackage[pagebackref,breaklinks,colorlinks,allcolors=cvprblue]{hyperref}

\title{SkyWard: Learning Visual Lookahead Risk\\When Local Geometry Fails in UAV-VLN}
\author{
Xiaoyu Zhai \qquad Shuxiang Zhang \qquad Zhuqing Wang$^{*}$\\
Taiyuan University of Technology\\
{\tt\small \{zhaixiaoyu0377, zhangshuxiang0767\}@link.tyut.edu.cn, wangzhuqing@tyut.edu.cn}\\
{\small $^*$Corresponding author.}
}
\hypersetup{
  pdftitle={SkyWard: Learning Visual Lookahead Risk When Local Geometry Fails in UAV-VLN},
  pdfauthor={Xiaoyu Zhai, Shuxiang Zhang, Zhuqing Wang}
}

\begin{document}
\twocolumn[{%
  \maketitle
  \vspace{-19pt}
  \begin{center}
    \includegraphics[width=\textwidth]{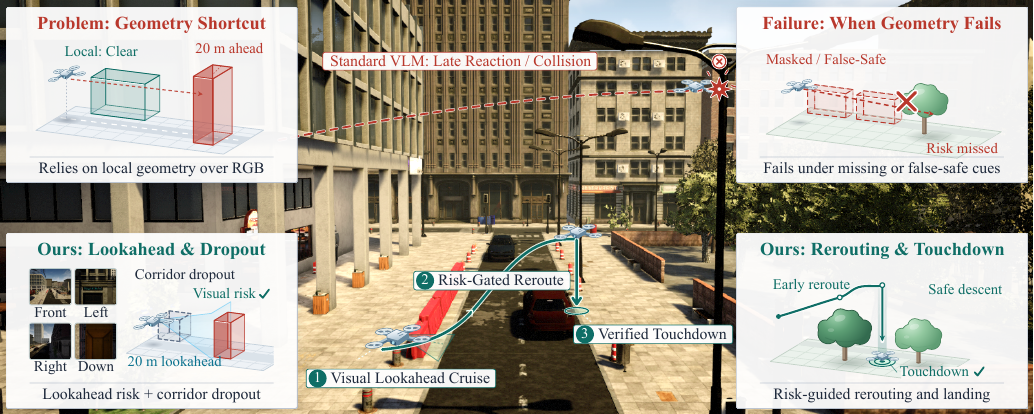}
    \captionsetup{hypcap=false}
    \captionof{figure}{\textbf{Overview of SkyWard.} Aerial VLMs trained with clean local geometry tend to rely heavily on nearby clearances over RGB images (top-left). Risk prediction can then fail when local cues are missing or misleading (top-right). SkyWard trains with $20\,\text{m}$ lookahead risk supervision and corridor dropout so the policy uses visual context (bottom-left), enabling risk-gated rerouting and verified touchdown (bottom-right). The overlaid flight paths are conceptual illustrations rather than paired closed-loop rollouts.}
    \label{fig:teaser}
  \end{center}
}]

\begin{abstract}
\par\vspace{-6pt}\noindent
Explicit local 3D geometry helps aerial vision-language models judge nearby obstacle clearance, yet training with reliable local cues can reduce the risk predictor's sensitivity to RGB when anticipating hazards farther ahead. We study this multimodal shortcut through controlled interventions on geometric and visual inputs and introduce SkyWard, a single-pass, multi-head policy for outdoor UAV Vision-Language Navigation (UAV-VLN). SkyWard predicts 20~m lookahead risk along future paths, uses visual risk to gate rerouting, and pairs cruise control with a separate landing procedure for verified physical touchdown. Across StartLux-4B and Qwen2.5-VL-3B, corridor dropout improves high-risk recall when clearances are masked and increases RGB sensitivity under clean geometry, while cross-trajectory conflict-aware training (+CAT) further improves recall under false-safe conflicts. Across 300 AirSim episodes, SkyWard Full achieves 73.3\% verified touchdown success at 89.1~ms median decision latency. In comparison, StartLux +CAT trades clean-depth success (67.3\%) for conflict robustness, Qwen2.5-VL-3B reaches 67.3\% after single-scalar stop-logit calibration, and a zero-retraining median filter recovers touchdown success under severe depth noise.
\par\vspace{-15pt}
\end{abstract}

\section{Introduction}
\label{sec:intro}

Unmanned aerial vehicles (UAVs) controlled by natural language may support urban inspection, search and rescue, and outdoor delivery~\cite{liu2023aerialvln,wang2024traveluav}. In cluttered 3D environments, a UAV must detect buildings, trees, and slopes early enough to reroute and descend for touchdown. Existing UAV Vision-Language Navigation (UAV-VLN) policies struggle to meet both demands~\cite{airforesight,wang2024traveluav,aerovla,aerodpo}. Autoregressive aerial Vision-Language-Action (VLA) models often infer slowly, react late to obstacles, or stop above canopies.

Prior work incorporates geometric cues through depth lifting~\cite{griduav} or a goal-directed corridor~\cite{dbfly2026}. We summarize the clearance of each candidate direction with a straight corridor built from the current depth views. Our $20\,\text{m}$ corridors therefore describe what is visible along those directions now, whereas the $20\,\text{m}$ risk target follows the expert's path. A turn can bring previously occluded obstacles into the swept volume, and a climb or descent can put the vehicle on a different approach to the same terrain. A local corridor can consequently report ample clearance even when hazards along the future path call for a change of course. We test whether training with reliable clearances makes the risk predictor less responsive to RGB, a form of multimodal shortcut learning~\cite{geirhos2020shortcut} (Fig.~\ref{fig:teaser}).

This raises two questions. First, \emph{how can a geometry-conditioned Vision-Language Model (VLM) use RGB when local cues are missing or confidently contradict the scene?} Explicitly missing clearances give the model a recognizable cue to fall back on vision. Under false-safe geometry the clearance values are present and plausible, so the policy must assess whether aligned RGB warrants overriding an apparently reliable input. Second, \emph{how should visual lookahead couple with explicit geometry during flight?} We evaluate whether the same controller can act on visual risk at low latency across backbones and when noisy depth degrades the local geometric checks.

We address these questions with SkyWard, a single-pass policy that encodes four RGB views, the instruction, target bearing, and local corridors to predict action utilities, 20~m lookahead risk, and arrival probability via three parallel heads (Fig.~\ref{fig:arch}). During training, future swept-clearance supervision and corridor perturbation encourage visual grounding when local geometry is missing or contradictory. During execution, predicted risk gates online rerouting alongside deterministic 3D guardrails, while arrival cues trigger a decoupled descent and verified touchdown procedure. We evaluate this design across terrains, VLM backbones, and degraded depth.

Our contributions are threefold:
\begin{itemize}[leftmargin=*,itemsep=1.5pt,topsep=2pt]
    \item \textbf{Diagnosing and mitigating geometric shortcuts.} Cross-backbone probes show that corridor dropout improves visual fallback. Conflict-aware training narrows the gap between false-safe and masked-geometry recall.
    \item \textbf{Single-pass lookahead and risk-gated control.} We use $20\,\text{m}$ swept-clearance supervision for risk-gated rerouting and evaluate arrival with an independent touchdown verifier.
    \item \textbf{Closed-loop evaluation across terrains, backbones, and noise.} Under a shared touchdown protocol, we compare with matched geometric and external baselines and evaluate stop-logit calibration for backbone transfer and zero-retraining depth filtering.
\end{itemize}

\section{Methodology}
\label{sec:method}

\subsection{Problem Setup and Touchdown Protocol}
\label{sec:method_setup}

At step $t$, the UAV receives instruction $L$, four $256\times256$ RGB views (front, left, right, down), aligned metric depth, and horizontal target bearing $\beta_t$. The simulator computes $\beta_t$ from a fixed ground-truth goal anchor and estimated odometry. The policy receives only the resulting angle, along with RGB and the text state. Metric depth is used for explicit local geometry and landing checks.

Beyond mid-air proximity~\cite{wang2024traveluav}, verified touchdown requires collision-free flight, a final 3D goal distance within $20\,\text{m}$, and independent AirSim verification. The verifier checks the simulator \texttt{Landed} state or uses a fallback based on fresh contact, near-zero motion, and central downward depth of at most $0.35\,\text{m}$ around disarm. The flight collision flag is recorded before the landing verifier takes over, so a later surface-contact event does not overwrite the flight outcome. In the fallback branch, the verifier checks stability across ten frames before disarming, then samples a separate ten-frame window after disarm to confirm that the vehicle remains still and that contact is fresh relative to the pre-landing baseline. Agreement across these windows prevents a single low depth reading from being treated as touchdown. This verifies stable simulated surface contact. Real-world landing-site safety remains untested.

\subsection{Ground-Clamped 3D Local Corridors}
\label{sec:method_geom}

\begin{figure*}[t]
    \centering
    \includegraphics[width=0.79\textwidth]{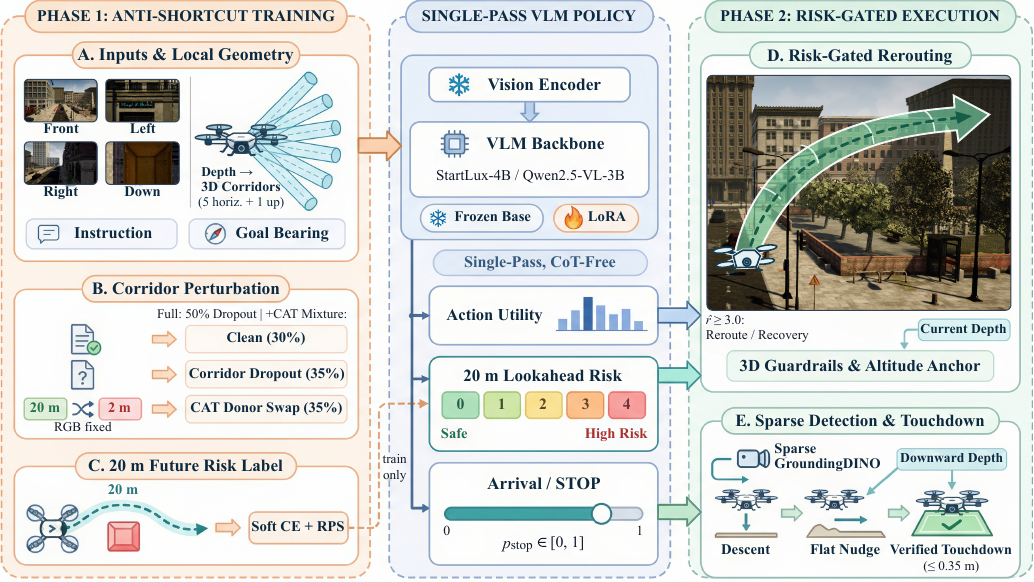}
    \captionsetup{skip=4pt}
    \caption{\textbf{Overview of SkyWard.} \textbf{Left (Phase 1):} Four-view RGB images, instruction, target bearing, and six ground-clamped 3D corridors (\textbf{A}) are shared inputs, while corridor perturbation (\textbf{B}: $50\%$ dropout for \texttt{Full}, or the shown $30\%/35\%/35\%$ clean/dropout/donor-swap mixture for \texttt{+CAT}) and 20~m future swept-clearance supervision (\textbf{C}) are applied strictly during training. \textbf{Center:} A single-pass VLM backbone with LoRA directly predicts action utilities, $20\,\text{m}$ lookahead risk, and arrival probability via three parallel linear heads. \textbf{Right (Phase 2):} Predicted risk gates online rerouting alongside 3D guardrails and altitude anchoring (\textbf{D}), while arrival cues wake sparse GroundingDINO and trigger decoupled descent, flat-spot nudging, and verified touchdown (\textbf{E}).}
    \label{fig:arch}
\end{figure*}

We back-project four-view metric depth in $[0.4,100)\,\text{m}$ into body-frame points $\mathcal{P}_t$ and evaluate $M = 6$ candidate corridors (five horizontal headings and one upward climb; Fig.~\ref{fig:arch}A) over $20\,\text{m}$ as elliptical tubes ($r_y = 1.15$~m, nominal $r_z = 0.80\,\text{m}$). Near the ground, symmetric tubes misread flat pavement as obstacle walls; we clamp the downward half-height of horizontal corridors by current above-ground-level (AGL) height $h_t^{\mathrm{AGL}}$:
\begin{equation}
    r_z^{-}(h_t^{\mathrm{AGL}}) = \min\!\big(0.80,\; \max(0.15,\; h_t^{\mathrm{AGL}} - 0.25)\big).
    \label{eq:clamp}
\end{equation}
Clearance $c_{t,k}\in[0,20]\,\text{m}$ is the third-nearest longitudinal point distance, with free-space ratio $f_{t,k}=c_{t,k}/20$. This rejects isolated outliers but can miss thin branches supported by fewer than three valid points. The text state card stores these scalars, $\beta_t$, AGL height, and recent motion.

\subsection{Single-Pass Policy and Anti-Shortcut Training}
\label{sec:method_policy}

\noindent\textbf{Single-pass multi-head architecture.}
We attach three parallel FP32 linear heads to a pretrained VLM backbone with autoregressive action and Chain-of-Thought (CoT) decoding disabled (Fig.~\ref{fig:arch}, Center), evaluating StartLux-4B~\cite{startlux2026decision} ($d = 2560$) and Qwen2.5-VL-3B~\cite{bai2025qwen25vl} ($d = 2048$). We freeze the vision encoder and base language weights, tuning only language-layer LoRA adapters~\cite{hu2022lora} ($r = 16$, $\alpha = 32$) and the three heads. Packing all four RGB views, $L$, $\beta_t$, and corridor descriptors into one prompt, the final hidden state $\mathbf{h}_t \in \mathbb{R}^d$ yields:
\begin{equation}
    \begin{aligned}
        \mathbf{q}_{a,t} &= \mathrm{softmax}(\mathbf{W}_a \mathbf{h}_t + \mathbf{b}_a),\quad a \in \{u, r, s\}, \\
        (\hat{\mathbf{u}}_t, \hat{\mathbf{p}}^{(r)}_t, \hat{\mathbf{s}}_t) &= (\mathbf{q}_{u,t}, \mathbf{q}_{r,t}, \mathbf{q}_{s,t}) \in \Delta^6 \times \Delta^4 \times \Delta^1.
    \end{aligned}
    \label{eq:heads}
\end{equation}
Here $\hat{\mathbf{u}}_t$ scores the six corridors plus \texttt{NONE} ($p_{\text{none},t} = \hat{u}_{t,7}$), $\hat{\mathbf{p}}^{(r)}_t$ predicts a 5-level ordinal risk ($0$: safe to $4$: high risk) with expected risk $\hat{r}_t = \sum_{k=0}^{4} k\,\hat{p}^{(r)}_{t,k}$, and $p_{\text{stop},t} = \hat{s}_{t,1}$.

\noindent\textbf{20~m future swept-clearance risk.}
To break local geometric shortcuts (Fig.~\ref{fig:arch}C), offline during label generation only, we fuse world-frame point clouds across the current and up to three future expert steps, sweeping the drone envelope along the future polyline and tangent extensions up to $20\,\text{m}$. The minimum future clearance $c_t^{\text{fut}}$ is mapped to a 5-level Gaussian ordinal soft label $\mathbf{y}_t^{(r)}$ ($\sigma = 0.6$)~\cite{diaz2019soft} and trained with Soft Cross-Entropy plus the strictly proper Ranked Probability Score (RPS)~\cite{epstein1969rps,gneiting2007strictly} ($K=5$):
\begin{equation}
    \mathcal{L}_{\text{RPS}} = \frac{1}{K-1} \sum_{k=1}^{K-1} \left( \sum_{j=0}^{k-1} \hat{p}^{(r)}_{t,j} - \sum_{j=0}^{k-1} y_{t,j}^{(r)} \right)^2.
    \label{eq:rps}
\end{equation}
For the hard categories used in evaluation, swept clearance below $4\,\text{m}$ corresponds to risk classes $3$--$4$. Each swept segment uses the third-nearest valid hit, taking the $20\,\text{m}$ range limit when fewer than three hits support a shorter clearance. The action soft targets combine progress along the expert path with clearance in the current candidate corridors. Thus both targets use geometric clearance, but a useful action now can coexist with high risk farther along the expert path.

\noindent\textbf{Training-time corridor dropout ($50\%$).}
For \texttt{Full}, we mask all clearances $c_{t,k}$ and ratios $f_{t,k}$ with probability $0.5$ per sample (Fig.~\ref{fig:arch}B), encouraging the model to use RGB when geometry is missing.

\noindent\textbf{Conflict-aware training (CAT).}
\texttt{+CAT} retains $30\%$ of corridor cards, masks $35\%$, and swaps $35\%$ with real cards from other trajectories ($25\%$ open, $10\%$ tight, Fig.~\ref{fig:arch}B). Donors are sampled independently of labels, the original RGB is retained, and incomplete cards fall back to masking.

\noindent\textbf{Arrival calibration and joint objective.}
Positive stop labels are assigned within 12~m of the target (falling back to expert-endpoint proximity on 16 Town07 paths whose spawned target lies further away). To prevent obstacle-recovery pauses from triggering stops, distant negative frames ($> 25\,\text{m}$) receive synthetic near-stationary scan histories with probability $0.35$ while keeping $y_t^{(s)} = 0$. The joint objective adds a base-model top-128 logit KL anchor~\cite{li2018lwf} ($\lambda_{\text{RPS}} = 0.5$, $\lambda_{\text{KL}} = 0.05$):
\begin{equation}
    \begin{aligned}
        \mathcal{L} &= \mathcal{L}_{\text{CE}}(\hat{\mathbf{u}}_t,\mathbf{y}_t^{(u)}) + \mathcal{L}_{\text{CE}}(\hat{\mathbf{p}}^{(r)}_t,\mathbf{y}_t^{(r)}) + \lambda_{\text{RPS}}\mathcal{L}_{\text{RPS}} \\
        &\quad + \mathcal{L}_{\text{CE}}(\hat{\mathbf{s}}_t,y_t^{(s)}) + \lambda_{\text{KL}}\mathcal{L}_{\text{KL}}\!\left(p_{\text{base}}^{\text{top-128}} \,\|\, p_{\theta}^{\text{top-128}}\right).
    \end{aligned}
    \label{eq:loss}
\end{equation}
On donor swaps, we mask the action CE and base-model KL terms in Eq.~\eqref{eq:loss}, retaining risk and stop supervision.

\subsection{Risk-Gated Control and Decoupled Touchdown}
\label{sec:method_ctrl}

\noindent\textbf{Risk-gated rerouting and 3D guardrails.}
We use the same controller and thresholds on all maps (Fig.~\ref{fig:arch}D--E). Recovery begins when predicted risk reaches $\hat{r}_t \ge 3.0$ (or $p_{\text{none},t} \ge 0.35$), while selected retries and detours require $\hat{r}_t < 2.8$. During cruise, predicted action utilities $\hat{\mathbf{u}}_t$ are fused with target bearing $\beta_t$, while deterministic 3D guardrails reject blocked corridors, shorten steps or reroute along tighter paths, and trigger tangential detours around persistent obstacles. A logical world-altitude anchor $z_{\text{anchor}}$ holds steady elevation during horizontal moves and updates only after explicit vertical moves or nudges.

\noindent\textbf{Sparse detection and decoupled touchdown.}
Rather than running GroundingDINO~\cite{liu2024groundingdino} on every frame, SkyWard wakes it sparsely on arrival cues---such as rising stop probability, over-target bearing flips, orbiting, or a low-frequency fallback. Above the terminal entry altitude, arrival cues latch continuous descent toward landing height while respecting downward clearance. Below this altitude, consecutive arrival confirmations from the stop head, detector, or their joint agreement initiate landing. Before disarming, SkyWard inspects downward depth flatness beneath the drone, executes up to two short horizontal nudges toward the flattest clear sector if the surface is uneven, and then disarms for independent touchdown verification.

\section{Experiments}
\label{sec:exp}

\subsection{Experimental Setup and Protocols}
\label{sec:exp_setup}

\noindent\textbf{Data splits and evaluation sets.}
Training ($594$ trajectories), offline probes ($1{,}235$ frames from $102$ trajectories), and blind testing ($300$ trajectories) share no trajectory IDs. Training uses \texttt{Carla\_Town07} and \texttt{ModernCityMap} on one RTX~4090. Blind testing is balanced across supervised fine-tuning (SFT)-seen \texttt{ModernCityMap} and SFT-unseen \texttt{ModularPark} and \texttt{TropicalIsland}. We select the Qwen stop-logit bias from $\{0.0,1.5,2.5,3.5\}$ in two terrain-balanced stages ($30$ and $90$ trajectories), ranking candidates by touchdown success rate, success weighted by path length (SPL), out-of-radius stops, and collisions. Neither stage shares a trajectory ID with the $300$ blind episodes. The calibration sets include all three terrains. We lock the bias before blind testing.

\begin{figure*}[t]
    \centering
    \includegraphics[width=\textwidth]{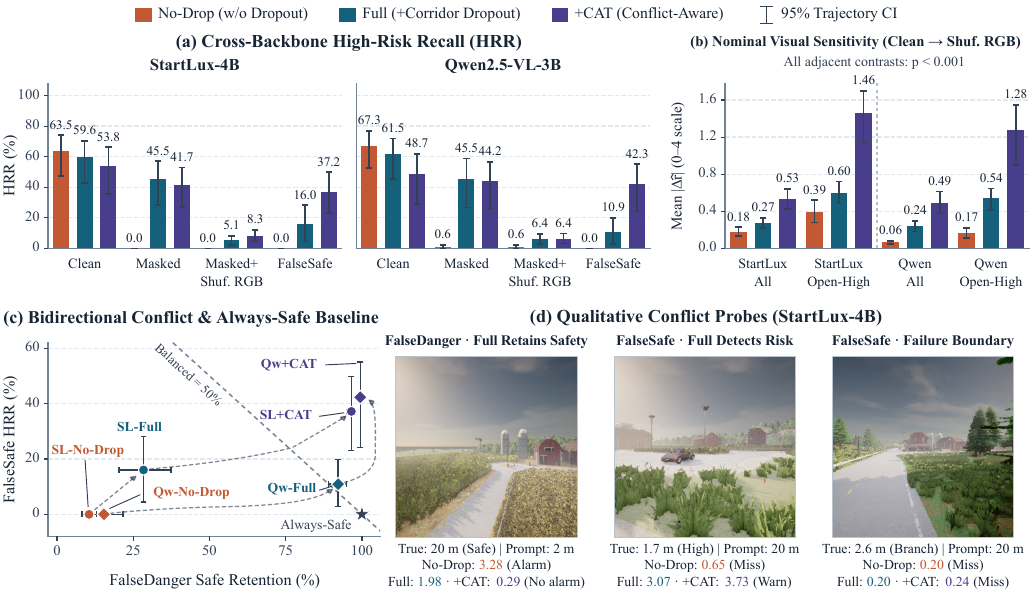}
    \caption{\textbf{Counterfactual diagnosis of visual under-reliance.} \textbf{(a)} Corridor dropout improves masked high-risk recall (HRR), while \texttt{+CAT} improves false-safe recall. \textbf{(b)} RGB shuffling shifts expected risk more from \texttt{No-Drop} to \texttt{Full} to \texttt{+CAT} (adjacent trajectory permutation tests, raw $p<0.001$). \textbf{(c)} Both \texttt{+CAT} variants exceed the $50\%$ always-safe diagonal. \textbf{(d)} StartLux-4B examples show a suppressed alarm, a detected hazard, and a foliage miss. The online alarm threshold is $3.0$.}
    \label{fig:counterfactual}
\end{figure*}

\noindent\textbf{Metrics, protocols, and statistical testing.}
We report verified touchdown success rate (SR), 20~m mid-air stopping rate (Legacy SR), oracle SR (OSR), SPL, collision rate (CR), and decision latency (Mean / P50). The alarm rate is the equal-weight episode mean of the fraction of steps with expected risk $\hat r_t\ge3.0$. All policies share the verifier (Sec.~\ref{sec:method_setup}). SkyWard uses four RGB views, corridors, and target bearing. Aero baselines~\cite{aerovla,aerodpo} use two views and seven directions. AirForesight~\cite{airforesight} uses five views with initial alignment ($\dagger$ marks oracle stage cues). Offline inference uses trajectory-clustered $95\%$ bootstrap confidence intervals (CIs) and $10{,}000$-draw permutation tests. Closed-loop comparisons use paired exact McNemar~\cite{mcnemar1947note} and Wilcoxon~\cite{wilcoxon1945individual} tests. We apply Holm correction~\cite{holm1979simple} within specified families.

\subsection{Counterfactual Mechanism Diagnosis}
\label{sec:exp_cf}

We compare \texttt{No-Drop} ($0\%$ corridor dropout), \texttt{Full} ($50\%$ corridor dropout), and \texttt{+CAT} across StartLux-4B and Qwen2.5-VL-3B on the $102$-trajectory offline pool (Fig.~\ref{fig:counterfactual} and Table~\ref{tab:counterfactual}). High-risk recall (HRR) and safe retention use argmax risk classes ($\ge 3$ and $< 3$), whereas alarms use expected risk $\hat{r}_t \ge 3.0$. FalseSafe scores high-risk frames after setting all corridor clearances to open values ($20\,\text{m}$). FalseDanger scores safe frames after setting them to tight values ($2\,\text{m}$). Both hold RGB and non-corridor state inputs fixed.

\noindent\textbf{Corridor dropout improves visual fallback.}
\texttt{No-Drop} has slightly higher clean HRR than \texttt{Full}. With corridors masked, \texttt{No-Drop} retains at most $0.6\%$ HRR, and \texttt{Full} retains $45.5\%$ on both backbones (Holm $p\le0.001$). Joint RGB shuffling across the four views lowers \texttt{Full} recall with corridors masked. Under clean geometry, expected-risk shifts after shuffling increase from \texttt{No-Drop} to \texttt{Full} to \texttt{+CAT}, overall and in open high-risk scenes (maximum clearance $\ge12\,\text{m}$, all adjacent raw permutation $p<0.001$).

Shuffling varies RGB alone, establishing causal sensitivity to RGB in this probe. Higher recall with aligned RGB shows that this sensitivity helps detect labeled hazards. Expected-risk shifts quantify prediction changes, while recall measures whether they improve hazard decisions. The probe cannot identify specific pixels or obstacles.

\noindent\textbf{Conflict training improves false-safe recall.}
\texttt{+CAT} raises FalseSafe HRR on both backbones (raw $p<0.001$). At the online threshold ($\hat{r}_t \ge 3.0$), recall rises from $5.8\%$ to $27.6\%$ on StartLux ($9$ to $43$ of $156$, raw $p<0.001$) and from $0.6\%$ to $20.5\%$ on Qwen ($1$ to $32$ of $156$, raw $p=0.0016$). Both variants exceed $65\%$ Balanced, and shuffling RGB under FalseSafe lowers recall (raw $p\le0.0013$). Clean HRR drops by $5.8$ pp on StartLux ($59.6\%$ to $53.8\%$) and $12.8$ pp on Qwen ($61.5\%$ to $48.7\%$). All six variants record zero false stops on distant stationary-history probes.

\begin{table*}[t]
    \centering
    \caption{\textbf{Cross-backbone probes ($1{,}235$ frames, $102$ trajectories).} Rates are percentages. FS Shuf.\ $\Delta$ is the recall change after shuffling RGB. Bold marks the best values within each backbone and the largest recall drop for FS Shuf. Balanced $=(\text{FS HRR}+\text{FD Safe})/2$. All ten specified trajectory-clustered probe contrasts (eight \texttt{Full} vs.\ \texttt{No-Drop} contrasts and two within-\texttt{Full} Masked-vs.-shuffled contrasts) reach Holm $p\le0.0132$. Each backbone contributes Masked HRR, the within-\texttt{Full} HRR drop after shuffling RGB with corridors masked, FalseDanger alarms ($\hat{r}_t \ge 3.0$), FalseSafe HRR, and Balanced. The HRR tests use $156$ frames/$59$ trajectories, FalseDanger $924$/$101$, and Balanced $1{,}080$/$102$. \texttt{+CAT} offline p-values are raw trajectory-permutation results outside this Holm family.}
    \label{tab:counterfactual}
    \footnotesize
    \renewcommand{\arraystretch}{0.98}
    \setlength{\tabcolsep}{3.9pt}
    \begin{tabular}{@{}llccccccc@{}}
        \toprule
        Backbone & Variant & Clean HRR $\uparrow$ & Masked HRR $\uparrow$ & \begin{tabular}{@{}c@{}}\texttt{FalseSafe}\\HRR $\uparrow$\end{tabular} & \makecell{FS Shuf.\ $\Delta$\\(pp)} & \begin{tabular}{@{}c@{}}\texttt{FalseDanger}\\Safe $\uparrow$\end{tabular} & FD Alarm $\downarrow$ & Balanced $\uparrow$ \\
        \midrule
        \multirow{3}{*}{StartLux-4B}
            & \texttt{No-Drop} & $\mathbf{63.5}$ & $0.0$ & $0.0$ & $0.0$ & $10.5$ & $68.9$ & $5.2$ \\
            & \texttt{Full} (+Dropout) & $59.6$ & $\mathbf{45.5}$ & $16.0$ & $-14.7$ & $28.4$ & $14.2$ & $22.2$ \\
            & \texttt{+CAT} (Conflict-Aware) & $53.8$ & $41.7$ & $\mathbf{37.2}$ & $\mathbf{-31.4}$ & $\mathbf{96.5}$ & $\mathbf{0.4}$ & $\mathbf{66.9}$ \\
        \midrule
        \multirow{3}{*}{Qwen2.5-VL-3B}
            & \texttt{No-Drop} & $\mathbf{67.3}$ & $0.6$ & $0.0$ & $0.0$ & $15.4$ & $42.2$ & $7.7$ \\
            & \texttt{Full} (+Dropout) & $61.5$ & $\mathbf{45.5}$ & $10.9$ & $-10.3$ & $92.2$ & $\mathbf{0.1}$ & $51.6$ \\
            & \texttt{+CAT} (Conflict-Aware) & $48.7$ & $44.2$ & $\mathbf{42.3}$ & $\mathbf{-37.2}$ & $\mathbf{99.5}$ & $0.2$ & $\mathbf{70.9}$ \\
        \bottomrule
    \end{tabular}
\end{table*}

\begin{table*}[t]
    \centering
    \caption{\textbf{Blind cross-terrain benchmark and fairness controls ($300$ episodes, $100$ per terrain).} All methods use the same AirSim touchdown verifier (Sec.~\ref{sec:method_setup}). $\dagger$ marks privileged stage prompts. $^*$ reports collision-free episode-end proximity (20~m) where Aero logs lack a separate \texttt{STOP} pose. The best results appear in bold. Calib.\ subtracts $b=3.5$ from the Qwen stop logit during dual-GPU unmerged-LoRA inference with a fixed controller and no retraining.}
    \label{tab:main}
    \small
    \renewcommand{\arraystretch}{0.98}
    \setlength{\tabcolsep}{1.5pt}
    \begin{tabular}{@{}lccccccc@{}}
        \toprule
        Method & City/Park/Isl.\ SR (\%) & SR (\%) $\uparrow$ & Leg.\ SR (\%) $\uparrow$ & OSR (\%) $\uparrow$ & SPL $\uparrow$ & CR (\%) $\downarrow$ & Mean / P50 (ms) $\downarrow$ \\
        \midrule
        AirForesight (No Asst.)~\cite{airforesight} & $0.0$ / $0.0$ / $1.0$ & $0.3$ & $2.7$ & $6.3$ & $0.003$ & $40.0$ & $397.5$ / $382.6$ \\
        AirForesight (GT Helper)$^\dagger$~\cite{airforesight} & $26.0$ / $21.0$ / $12.0$ & $19.7$ & $43.3$ & $56.3$ & $0.146$ & $16.7$ & $366.7$ / $347.1$ \\
        AeroVLA-7B~\cite{aerovla} & $21.0$ / $17.0$ / $37.0$ & $25.0$ & $53.0^{*}$ & $60.7$ & $0.165$ & $15.0$ & $254.4$ / $231.8$ \\
        AeroVLA-2B~\cite{aerovla} & $41.0$ / $33.0$ / $41.0$ & $38.3$ & $59.3^{*}$ & $62.7$ & $0.262$ & $11.0$ & $205.8$ / $158.4$ \\
        AeroDPO-2B~\cite{aerodpo} & $50.0$ / $33.0$ / $38.0$ & $40.3$ & $67.0^{*}$ & $73.3$ & $0.266$ & $9.0$ & $156.4$ / $145.5$ \\
        \midrule
        No-VLM (Matched Shell) & $40.0$ / $43.0$ / $49.0$ & $44.0$ & $51.7$ & $66.7$ & $0.303$ & $20.0$ & $156.9$ / $150.0$ \\
        AeroDPO-2B + SkyWard TD & $63.0$ / $38.0$ / $52.0$ & $51.0$ & $66.3$ & $72.7$ & $0.339$ & $\mathbf{7.3}$ & $156.8$ / $145.4$ \\
        SkyWard (7-Bin Bearing) & $68.0$ / $79.0$ / $63.0$ & $70.0$ & $76.3$ & $81.3$ & $0.394$ & $8.0$ & $\mathbf{126.0}$ / $89.5$ \\
        \midrule
        SkyWard (Qwen2.5-VL-3B) & $59.0$ / $50.0$ / $60.0$ & $56.3$ & $60.3$ & $61.3$ & $0.323$ & $9.7$ & $153.3$ / $115.7$ \\
        SkyWard (Qwen2.5-VL-3B, Calib.) & $62.0$ / $75.0$ / $65.0$ & $67.3$ & $73.3$ & $81.0$ & $0.360$ & $11.0$ & $180.9$ / $132.9$ \\
        \rowcolor{rowhl}
        SkyWard (StartLux-4B) & $\mathbf{70.0}$ / $\mathbf{82.0}$ / $\mathbf{68.0}$ & $\mathbf{73.3}$ & $\mathbf{79.0}$ & $\mathbf{82.3}$ & $\mathbf{0.432}$ & $10.7$ & $127.4$ / $\mathbf{89.1}$ \\
        \bottomrule
    \end{tabular}
\end{table*}

\subsection{Cross-Terrain Closed-Loop Evaluation}
\label{sec:exp_main}

On $300$ blind episodes (Table~\ref{tab:main}), \texttt{SkyWard Full} (StartLux-4B) reaches $73.3\%$ verified physical-touchdown SR at $89.1\,\text{ms}$ P50 latency, significantly outperforming the matched \texttt{No-VLM} controller and all five external baseline configurations (all Holm-adjusted SR $p < 0.001$).

\begin{table*}[t]
    \centering
    \caption{\textbf{Closed-loop ablations in the same controller ($300$ episodes each).} $\Delta\mathrm{SR}$ is relative to \texttt{Full}. The nine-test Holm family includes four core removals, online risk gating, Clean \texttt{No-Drop}, and three fairness controls. \texttt{+CAT} has raw exact McNemar $p=0.063$ and is outside that family.}
    \label{tab:ablation}
    \small
    \renewcommand{\arraystretch}{0.98}
    \setlength{\tabcolsep}{3.3pt}
    \begin{tabular}{@{}lccccccc@{}}
        \toprule
        Configuration & City/Park/Isl.\ SR (\%) & SR (\%) $\uparrow$ & $\Delta$SR (pp) & OSR (\%) $\uparrow$ & SPL $\uparrow$ & CR (\%) $\downarrow$ & P50 (ms) $\downarrow$ \\
        \midrule
        \rowcolor{rowhl}
        SkyWard Full & $70.0$ / $\mathbf{82.0}$ / $68.0$ & $\mathbf{73.3}$ & -- & $82.3$ & $\mathbf{0.432}$ & $\mathbf{10.7}$ & $89.1$ \\
        w/o Corridor Dropout (\texttt{No-Drop}) & $\mathbf{72.0}$ / $74.0$ / $\mathbf{71.0}$ & $72.3$ & $\mathbf{-1.0}$ & $\mathbf{82.7}$ & $0.411$ & $11.0$ & $103.8$ \\
        + Conflict-Aware Training (CAT) & $65.0$ / $74.0$ / $63.0$ & $67.3$ & $-6.0$ & $76.7$ & $0.393$ & $12.3$ & $104.2$ \\
        w/o Online Risk Gate (Inference) & $61.0$ / $75.0$ / $64.0$ & $66.7$ & $-6.7$ & $80.7$ & $0.386$ & $12.3$ & $93.4$ \\
        Replace learned \texttt{STOP} with always-on DINO & $50.0$ / $46.0$ / $66.0$ & $54.0$ & $-19.3$ & $79.0$ & $0.276$ & $13.7$ & $252.7$ \\
        w/o 4B VLM (No-VLM) & $40.0$ / $43.0$ / $49.0$ & $44.0$ & $-29.3$ & $66.7$ & $0.303$ & $20.0$ & $150.0$ \\
        w/o 3D Corridor Guardrails & $29.0$ / $45.0$ / $57.0$ & $43.7$ & $-29.7$ & $52.0$ & $0.266$ & $35.0$ & $\mathbf{88.7}$ \\
        w/o Terminal Descent \& Landing & $27.0$ / $10.0$ / $1.0$ & $12.7$ & $-60.7$ & $51.0$ & $0.077$ & $12.7$ & $112.2$ \\
        \bottomrule
    \end{tabular}
\end{table*}

\noindent\textbf{Touchdown verification exposes mid-air failures.}
AeroDPO-2B achieves $40.3\%$ touchdown SR and $67.0\%$ episode-end proximity, a proxy where native STOP poses are absent. AeroVLA-7B is slower and lands less often than its 2B counterpart. Without oracle stage cues, AirForesight can enter the goal radius and remain airborne.

\noindent\textbf{Controlling for landing and bearing resolution.}
Attaching SkyWard's touchdown module improves AeroDPO-2B success (Holm $p = 0.011$), confirming its standalone utility. Even under matched seven-bin bearing, SkyWard retains a $+19.0\text{ pp}$ advantage (Holm $p < 0.001$). Both the bearing-controlled advantage and the gains from stop calibration are concentrated in SFT-unseen \texttt{ModularPark}. The paired comparisons establish these differences without isolating terrain-specific causes. Across external systems, the number of camera views, direct access to metric depth, and training data still differ, even when all runs share the touchdown verifier.

\noindent\textbf{Cross-backbone transfer and calibration.}
On Qwen, $b=3.5$ reduces out-of-radius STOPs by $54$ (at both STOP trigger and episode end) and raises SR by $11.0$ pp to $67.3\%$ (raw exact McNemar $p=0.0010$, discordant counts $65/32$). SFT-unseen \texttt{ModularPark} contributes $25$ of the $33$ net additional successes and is the only collision-free map. City CR rises from $2\%$ to $9\%$, while Island CR falls from $27\%$ to $24\%$. The stop head participates in $230/245$ stops ($93.9\%$), and $224/245$ ($91.4\%$) pass touchdown verification. The SR comparison to 4B \texttt{Full} gives raw McNemar $p=0.082$. The calibrated model uses dual-GPU inference with unmerged LoRA adapters. In the $90$-episode validation, $b=3.5$ increases median decision latency by $1.7\,\text{ms}$ relative to $b=0$ on the same dual-GPU LoRA setup.

\noindent\textbf{Stability and terrain safety.}
SR is $72.2\%\pm2.5$ pp across three training seeds and $71.1\%\pm2.2$ pp across three runs of the same weights (mean $\pm$ std.). On \texttt{TropicalIsland}, the main run has $19.0\%$ CR ($13$ vegetation, $6$ cliff-face collisions) versus $7.0\%$ for AeroDPO-2B. Island CR is $25.3\%\pm5.5$ pp across training seeds. In the $300$-episode \texttt{Full} run, the fallback verifies $239$ of $261$ stops, with $220$ inside the goal radius and $19$ outside. Four of the $220$ successes ($1.8\%$) are on non-bare surfaces (three on vegetation and one on street clutter).

\begin{table}[t]
    \centering
    \caption{\textbf{Severe depth-noise stress test ($20\%$ multiplicative noise and $15\%$ missing pixels on policy depth; $300$ paired episodes).} All rates are in percent, alarms denote episode-averaged steps with $\hat{r}_t \ge 3.0$, and the independent touchdown verifier reads clean simulator depth. \texttt{+Med5} applies a zero-retraining CPU boundary-preserving $5\times 5$ median filter to degraded policy depth prior to corridor and landing checks.}
    \label{tab:noise}
    \footnotesize
    \renewcommand{\arraystretch}{0.98}
    \setlength{\tabcolsep}{2.3pt}
    \begin{tabular*}{\columnwidth}{@{\extracolsep{\fill}}llccccc@{}}
        \toprule
        Model & Terrain & \shortstack{OSR\\(\%) $\uparrow$} & \shortstack{Leg.\ SR\\(\%) $\uparrow$} & \shortstack{SR\\(\%) $\uparrow$} & \shortstack{CR\\(\%) $\downarrow$} & \shortstack{Alarm\\(\%) $\downarrow$} \\
        \midrule
        \multirow{4}{*}{\texttt{Full Severe}} & City & $93.0$ & $59.0$ & $30.0$ & $3.0$ & $1.4$ \\
         & Park & $89.0$ & $28.0$ & $17.0$ & $\mathbf{0.0}$ & $3.6$ \\
         & Island & $\mathbf{95.0}$ & $70.0$ & $31.0$ & $4.0$ & $\mathbf{1.1}$ \\
         & Overall & $92.3$ & $52.3$ & $26.0$ & $2.3$ & $2.0$ \\
        \midrule
        \multirow{4}{*}{\texttt{No-Drop Severe}} & City & $91.0$ & $51.0$ & $21.0$ & $4.0$ & $5.3$ \\
         & Park & $90.0$ & $36.0$ & $17.0$ & $\mathbf{0.0}$ & $7.9$ \\
         & Island & $\mathbf{95.0}$ & $70.0$ & $34.0$ & $6.0$ & $2.5$ \\
         & Overall & $92.0$ & $52.3$ & $24.0$ & $3.3$ & $5.2$ \\
        \midrule
        \multirow{4}{*}{\shortstack[l]{\texttt{Full Severe}\\\texttt{+ Med5}}} & City & $82.0$ & $76.0$ & $72.0$ & $10.0$ & $6.4$ \\
          & Park & $84.0$ & $\mathbf{78.0}$ & $\mathbf{73.0}$ & $\mathbf{0.0}$ & $6.3$ \\
          & Island & $77.0$ & $75.0$ & $67.0$ & $22.0$ & $4.9$ \\
          & Overall & $81.0$ & $76.3$ & $70.7$ & $10.7$ & $5.9$ \\
        \bottomrule
    \end{tabular*}
\end{table}

\subsection{Ablations and Depth-Noise Stress Test}
\label{sec:exp_ablation}

\noindent\textbf{Closed-loop component ablations.}
All four core removals remain significant (nine-test Holm $p<6.7\times10^{-8}$, Table~\ref{tab:ablation}). Removing either the 4B policy or 3D guardrails drops SR below $45\%$. Always-on DINO reduces SR by $19.3$ pp and raises P50 latency by $2.8\times$, whereas sparse gating uses the detector on $22.0\%$ of steps. Removing terminal descent and flat-spot nudging leaves many episodes above the landing entry gate. Online risk gating increases observed SR by $6.7$ pp (raw $p=0.031$, Holm $p=0.062$). Adding \texttt{+CAT} to the Holm family gives $p=0.092$ for risk gating and $p=0.126$ for \texttt{+CAT}, with the same significance conclusions.

Under clean depth, \texttt{+CAT} reaches the goal region in $17$ fewer episodes and achieves $18$ fewer touchdowns than \texttt{Full} (Table~\ref{tab:ablation}). This comparison jointly varies mixture ratios, donor swaps, and loss masking. Clean \texttt{No-Drop} and \texttt{Full} yield $72.3\%$ and $73.3\%$ SR ($p=0.830$). \texttt{No-Drop} has a higher online episode alarm rate ($8.6\%$ vs.\ $5.5\%$), a paired difference of 3.1~pp (95\% CI [1.8, 4.3]~pp, raw $p<0.001$), linking offline shortcut reliance to online behavior.

\begin{figure*}[!t]
    \centering
    \includegraphics[width=0.95\textwidth]{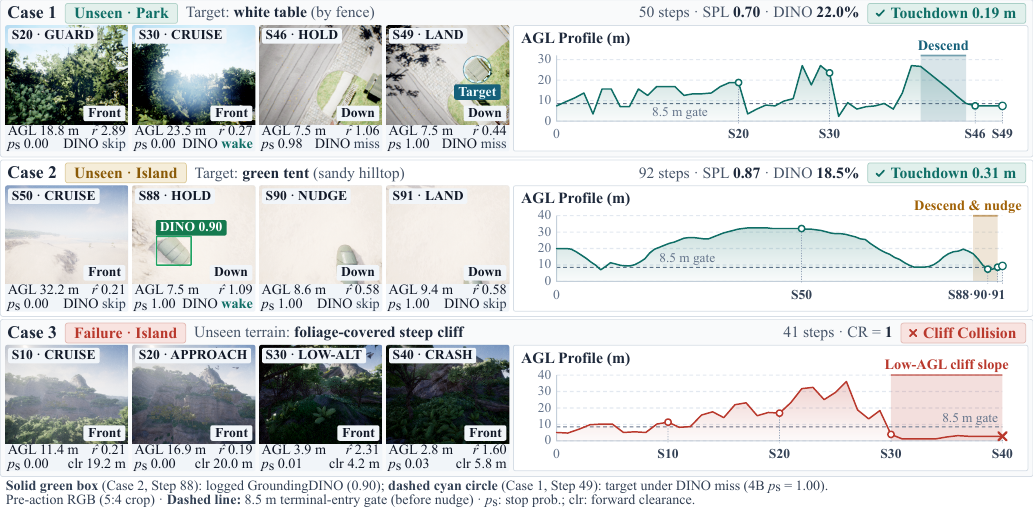}
    \caption{\textbf{Qualitative rollouts.} \textbf{Case~1} (\texttt{ModularPark}): guarded over-canopy routing and model-confirmed landing. \textbf{Case~2} (\texttt{TropicalIsland}): DINO triggers at S88 (7.5~m AGL, 8.5~m entry gate), followed by two nudges (S89--S90) and a landing command issued at S91. \textbf{Case~3} (\texttt{TropicalIsland}): foliage on rising terrain precedes a cliff collision. Badges show post-disarm depth medians ($0.19\,\text{m}$, $0.31\,\text{m}$).}
    \label{fig:qual}
\end{figure*}

\noindent\textbf{Severe depth-noise stress test.}
With $20\%$ multiplicative depth noise and $15\%$ missing pixels (Table~\ref{tab:noise}), \texttt{No-Drop} has $2.55\times$ the episode alarm rate of \texttt{Full} (Holm $p<0.001$). Timeouts affect $122/300$ \texttt{Full} episodes ($40.7\%$) and $120/300$ \texttt{No-Drop} episodes ($40.0\%$). Med5 raises \texttt{Full} touchdown SR from $26.0\%$ to $70.7\%$ ($+44.7$ pp, raw $p<0.001$) and reduces timeouts from $122$ to $8$. OSR falls from $92.3\%$ to $81.0\%$ ($34$ fewer episodes) and CR rises from $2.3\%$ to $10.7\%$ ($25$ more collisions). SR is $2.7$ pp below clean \texttt{Full} (raw $p=0.445$), with $89.0\,\text{ms}$ median decision latency.

Multiplicative spikes can make downward clearance appear shorter and inflate the depth spread used to judge surface flatness. A distorted altitude estimate can delay the transition from cruise to descent, while inflated depth variation can cause a candidate touchdown patch to fail the flatness gate. These effects can block deterministic descent or landing checks even after the policy guides the UAV into the goal region, leaving some runs airborne until the step limit. Med5 alters corridor estimation, altitude estimation, and landing checks simultaneously, so the recovery cannot be attributed to a single component. The independent verifier reads clean depth throughout.

\subsection{Qualitative Rollouts and Failure Boundaries}
\label{sec:exp_qual}

In Fig.~\ref{fig:qual}, Case~1 lands on the model stop head alone after GroundingDINO misses the target at S46 and S49. At S20, its expected risk of $2.89$ is below the alarm threshold of $3.0$. In Case~2, the detector stays idle during open-dune cruise at S50 and wakes near the tent at S88. Two flat-spot nudges, including a $2.5\,\text{m}$ move at S90, shift the landing site away from the tent and onto level sand. In Case~3, the UAV hits an unseen foliage-covered cliff at S40, with predicted risk $\hat{r}_t=1.60$ below the $3.0$ alarm threshold.

\section{Related Work}
\label{sec:related}

\paragraph{Aerial VLN policies and evaluation.}
\label{sec:rw_vln}
Vision-Language Navigation (VLN) moved from indoor ground scenes~\cite{anderson2018r2r,krantz2020vlnce} to outdoor 3D airspace via AerialVLN~\cite{liu2023aerialvln}, CityNav~\cite{lee2025citynav}, and TravelUAV~\cite{wang2024traveluav}. Although TravelUAV enables continuous flight in AirSim, standard evaluation still credits stopping anywhere inside a 20~m sphere, often with an oracle stage prompt. Recent benchmarks such as HUGE-Bench~\cite{guo2026hugebench} and KinoUAV~\cite{yang2026kinouav} improve realism and stability, yet remain focused on mid-air arrival or flight collisions rather than post-disarm ground contact.
Recent aerial VLAs map images and instructions to commands via waypoint or Chain-of-Thought decoding~\cite{wang2024traveluav,cai2025flightgpt}, future spatial or visual imagination~\cite{airforesight,protovisnav}, or preference and rollout refinement~\cite{aerovla,aerodpo,aerorsi,zhou2026flyasinstructed}. For faster inference, FSD-VLN~\cite{fsdvln2026}, LightVLN~\cite{lightvln2026}, and VLN-AR~\cite{vlnar2026} compress tokens or decouple planners. SkyWard instead runs in a single forward pass without oracle stage cues, evaluated with all baselines under a shared touchdown verifier.

\paragraph{3D geometry and safety corridors.}
\label{sec:rw_geom}
Classical UAV planners enforce local collision constraints through explicit free-space models such as Safe Flight Corridors~\cite{liu2017sfc}, FASTER~\cite{tordesillas2021faster}, and EGO-Planner~\cite{zhou2021egoplanner}, but lack language grounding and long-horizon visual foresight. Recent UAV-VLN systems integrate 3D geometry into VLMs: DBFly~\cite{dbfly2026} pairs spatial deliberation with goal corridors, while GRID-UAV~\cite{griduav} combines depth lifting with geometric feature alignment while retaining the inference latency of a large VLA. SkyWard pairs ground-clamped 3D corridors with $20\,\text{m}$ lookahead risk for rerouting.

\paragraph{Multimodal shortcuts and modality dropout.}
\label{sec:rw_shortcut}
Policies conditioned on clean state cues are prone to shortcut learning~\cite{geirhos2020shortcut}, causal misidentification~\cite{dehaan2019causal}, and imitation inertia~\cite{codevilla2019exploring}. Recent embodied-AI studies examine related multi-sensor failures: Fang et al.~\cite{fang2026when} test visual priors overriding language in manipulation VLAs; Yang et al.~\cite{yang2026entanglement} regularize modality entanglement under limited demonstrations; LEAP~\cite{fang2026leap} shows proprioception can undermine privileged 3D geometry supervision; and Targeted Modality Dropout~\cite{suzuki2026tmd} drops dominant inputs to handle partial sensor or vision loss. Modality dropout addresses missing inputs. We also test present but contradictory geometry, pairing corridor swaps with RPS risk supervision~\cite{epstein1969rps}.

\section{Limitations and Conclusion}
\label{sec:conclusion}

\noindent\textbf{Limitations.}
First, conflict-aware training lowers high-risk recall under clean geometry and reduces closed-loop goal-region coverage. The contributions of mixture proportions, donor swaps, and loss masking remain unresolved.

Second, collisions remain more frequent on unseen foliage-covered slopes in \texttt{TropicalIsland}. The verifier confirms simulated surface contact and settling. Outdoor landing also requires assessing surface suitability, since a patch can satisfy simulated contact checks even when its material or vegetation makes it \mbox{unsuitable for physical touchdown.}

Third, the AirSim evaluation uses metric depth and a relative bearing derived from a fixed target anchor. Zero-shot monocular depth would need to maintain metric scale over time, since clearance and descent checks both use thresholds in meters. The relative bearing also depends on the vehicle pose estimate and availability of an accurate target anchor. Outdoor flight tests are needed to determine how depth scale drift and bearing errors interact when all these inputs are estimated from onboard sensing.

\paragraph{Conclusion and discussion.} Our counterfactual probes and closed-loop trials show that adding reliable 3D geometry to an aerial VLM creates a hidden shortcut: strong clean-depth performance can coexist with weak visual grounding when local cues disappear or contradict the scene. Training-time corridor dropout restores visual fallback, and conflict-aware swapping substantially improves false-safe hazard detection, yet exposes a clear trade-off with clean-depth accuracy and goal coverage. Moving beyond input perturbation toward explicit uncertainty-aware fusion between visual and geometric streams is a natural next step for resolving this trade-off. More broadly, our depth-noise and touchdown analyses suggest that outdoor UAV-VLN systems benefit from separating policy robustness from front-end sensing errors and from evaluating physical surface contact \mbox{rather than mid-air proximity.}

\clearpage
{\small
\bibliographystyle{ieeenat_fullname}
\bibliography{references}
}
\end{document}